\pdfoutput=1
\documentclass{article}

\usepackage{arxiv}

\usepackage[utf8]{inputenc}
\usepackage[T1]{fontenc}
\usepackage{hyperref}
\usepackage{url}
\usepackage{xurl}
\usepackage{booktabs}
\usepackage{tabularx}
\usepackage{amsmath}
\usepackage{amsfonts}
\usepackage{microtype}
\usepackage{graphicx}
\usepackage[numbers,sort&compress]{natbib}
\usepackage{doi}
\usepackage{enumitem}
\usepackage[dvipsnames]{xcolor}

\newcolumntype{Y}{>{\raggedright\arraybackslash}X}
\newcolumntype{L}[1]{>{\raggedright\arraybackslash}p{#1}}
\newcommand{\passk}[1]{pass$^{#1}$}

\title{Mortgage-Bench: A Benchmark for End-to-End Mortgage Loan Processing Agents}

\date{Version 3 \textperiodcentered{} December 2026}

\usepackage{authblk}

\author[1]{Nathan Sekar}
\author[1]{Jo\~ao Aires de Matos}
\author[1]{Michael Vandi}
\affil[1]{Addy AI}

\renewcommand{\shorttitle}{Mortgage-Bench}

\hypersetup{
pdftitle={Mortgage-Bench: A Benchmark for End-to-End Mortgage Loan Processing Agents},
pdfsubject={cs.CL, cs.AI},
pdfauthor={Nathan Sekar, Joao Aires de Matos, Michael Vandi},
pdfkeywords={mortgage processing, underwriting, language models, AI agents, agent evaluation, benchmark, document reasoning, synthetic data},
colorlinks=true, linkcolor=blue!50!black, citecolor=blue!50!black, urlcolor=blue!50!black,
}

\begin{document}
\maketitle

\begin{abstract}
Mortgage processing agents must gather evidence from many documents, resolve conflicts, apply program rules, and justify a credit decision. Existing evaluations test isolated extraction or question answering, not this workflow. Mortgage-Bench is a synthetic benchmark of 150 cases across FHA, VA, USDA, jumbo, and DSCR loans at three difficulty levels. The agent completes and cites an application, reconciles conflicts, flags risks, assesses readiness, and recommends Approve, Suspend, or Deny. Six weighted components give a score from 0 to 1; a wrong decision caps the score at 0.50, and a case passes at 0.80. With three tries per case and the standard prompt, which states few of the synthetic program thresholds that set the gold decisions and asks agents to prefer Suspend, Claude Sonnet 5.5 and GPT-5.6 Luna passed about 38\% of attempts and Gemini 3.8 Flash passed none. A document heuristic with no language model, which applies those thresholds, chose the right decision in 97 of 150 cases, more than any model under that prompt, yet passed none. With the thresholds and decision policy in the prompt, Sonnet 5.5 and Luna passed 74.7\% and 70.7\% of attempts and chose the right decision in 87--88\%, above the heuristic; Gemini 3.8 Flash reached 91\% decision accuracy but still passed none. In every run, agents were better at extraction and citation than at readiness. We report pass rate and decision accuracy as the primary metrics.
\end{abstract}


\section{Introduction}

Mortgage origination is an evidence-integration problem. A processor combines income, asset, credit, employment, and property documents, and the recommendation must rest on a documented ability-to-repay assessment \citep{r1,r2} and on program rules from FHA, VA, USDA, and private investors \citep{r3,r4,r5}. Production costs averaged \$10,936 per loan in the second quarter of 2026 \citep{r6}, and purchase loans took 36.8 days to close \citep{r7}.

Lenders are adopting AI, and oversight is following: Freddie Mac and Fannie Mae require AI governance frameworks \citep{r8,r9}, model risk guidance leaves agentic AI out of scope \citep{r10}, and every denial needs specific reasons \citep{r11,r12}.

Evaluation has moved to multi-metric, interactive, and workplace settings that grade the final system state \citep{r13,r14,r15,r16,r17,r18,r19}, but financial benchmarks still focus on question answering \citep{r20,r21,r22}, and the closest lending benchmark, MortarBench, tests single-turn questions over synthetic bank statements \citep{r23}. We know of no public benchmark that covers the full processor workflow.

Mortgage-Bench fills this gap. Its tasks follow the pipeline of a production mortgage platform, but its data is fully synthetic, so it is reproducible and exposes no personal data. It is a research benchmark, not a compliance test. Contributions:

\begin{enumerate}
  \item A simulated processor workstation with five surfaces, including an authoritative verification portal (Section~\ref{sec:environment}).
  \item 150 seeded cases: five programs, three difficulty levels, ten cases each (Section~\ref{sec:cases}).
  \item A six-component rubric that caps the score when the final decision is wrong (Section~\ref{sec:scoring}).
  \item An evaluation of four language models with one try per case, three current models with three tries per case under two prompts (with and without the program rules), and three reference agents (Sections~\ref{sec:results} and~\ref{sec:discussion}).
\end{enumerate}

\section{Related Work}

Agent benchmarks evaluate models inside simulated web, desktop, and enterprise systems and grade the resulting state \citep{r24,r25,r26,r27,r28,r29,r30}; $\tau$-bench added \passk{k}, the chance that all $k$ trials succeed \citep{r16}. Financial and document benchmarks test extraction and question answering \citep{r31,r32,r33,r34,r35}. Medicine, law, and insurance underwriting have expert-designed agent benchmarks \citep{r36,r37,r38}, and language models have shown racial disparities in underwriting recommendations \citep{r39,r40}. Table~\ref{tab:related} compares the closest benchmarks; we follow recent guidance on validity, cost, and statistics \citep{r41,r42,r43,r44,r45,r46,r47,r48,r49,r50}.

\begin{table}[htbp]
  \caption{Mortgage-Bench compared with the closest prior benchmarks.}
  \label{tab:related}
  \centering
  \small
  \begin{tabularx}{\textwidth}{@{}L{2.6cm}YYYY@{}}
    \toprule
    Benchmark & Domain & Interaction & Evidence & What is scored \\
    \midrule
    FinanceBench \citep{r22} & Corporate finance & Single-turn question answering & Public company filings & Answer correctness against evidence-backed answers \\
    $\tau$-bench \citep{r16} & Retail and airline customer service & Multi-turn tool use with a simulated user & Databases and policy documents & Final database state; \passk{k} \\
    TheAgentCompany \citep{r19} & Company operations & Multi-step tool use & Intranet applications and files & Checkpoint-based partial credit \\
    UNDERWRITE \citep{r38} & Insurance underwriting & Multi-step tool use & Environments co-designed with underwriting experts & Task success and repeated-trial reliability \\
    MortarBench \citep{r23} & Mortgage origination & Single-turn question answering & Synthetic bank statements and loan application data & Exact match and F1 \\
    \midrule
    \textbf{Mortgage-Bench} & Mortgage processing & Multi-step work across five surfaces & Synthetic loan package, email inbox, verification portal & Six components with a decision cap; pass at 0.80 \\
    \bottomrule
  \end{tabularx}
\end{table}

\section{Domain Background}

\subsection{The processing workflow}

Processors collect and verify documents, enter loan data, order verifications, and resolve discrepancies before an underwriter decides. Automated underwriting systems set much of the required documentation \citep{r3,r51,r52} and, like Mortgage-Bench, do not assess legal compliance \citep{r51}.

\subsection{Loan programs}

The five programs differ in who sets the rules and what evidence decides eligibility (Table~\ref{tab:programs}). Mortgage-Bench uses synthetic rules and thresholds; its cases do not state any program's actual policy.

\begin{table}[htbp]
  \caption{Loan programs in Mortgage-Bench and the real-world features they abstract.}
  \label{tab:programs}
  \centering
  \small
  \begin{tabularx}{\textwidth}{@{}L{1.4cm}L{3.6cm}Y@{}}
    \toprule
    Program & Governing guidance & Features that shape the workflow \\
    \midrule
    FHA & HUD Handbook 4000.1 \citep{r3} & Mortgage insurance; TOTAL Mortgage Scorecard used through an automated underwriting system, with Accept or Refer outcomes; manual underwriting after a Refer \\
    VA & VA Pamphlet 26-7 \citep{r4} & Residual income test alongside the debt-to-income ratio; a ratio above 41\% calls for closer scrutiny unless residual income exceeds the guideline by at least 20\%; VA sets no minimum credit score \\
    USDA & HB-1-3555 \citep{r5}; 7 CFR 3555.10 \citep{r53} & Household income at or below the program's moderate income limit; eligible rural property location; Guaranteed Underwriting System \\
    Jumbo & Private investor guidelines & Loan amount above the county conforming loan limit (2026 baseline for one-unit properties: \$832,750; high-cost ceiling: \$1,249,125) \citep{r54}; typically stricter reserve and documentation requirements \\
    DSCR & Private investor guidelines & Business-purpose credit on non-owner-occupied rental property, outside Regulation Z and the Ability-to-Repay rule \citep{r55}; qualification on property cash flow, where DSCR is gross monthly rent divided by principal, interest, taxes, insurance, and association dues (PITIA), with minimums near 1.00 that vary by lender \citep{r56} \\
    \bottomrule
  \end{tabularx}
\end{table}

\subsection{Decision semantics}

\textbf{Approve:} the file supports the loan, usually with conditions, which Regulation C splits into underwriting and closing conditions \citep{r57}. \textbf{Suspend:} the file cannot be decided until information is obtained; Regulation B then requires a notice of incompleteness or of adverse action \citep{r12}. \textbf{Deny:} the loan cannot be made on the program's terms, and the reasons must be specific \citep{r11,r12}. Mortgage-Bench therefore scores the rationale with the decision.

\section{Benchmark Design}

\subsection{Environment}
\label{sec:environment}

Each case gives the agent five surfaces (Table~\ref{tab:surfaces}). The inbox may contradict a document, and the verification portal is authoritative when sources conflict.

\begin{table}[htbp]
  \caption{Information surfaces available to the agent in each case.}
  \label{tab:surfaces}
  \centering
  \small
  \begin{tabularx}{\textwidth}{@{}L{3.2cm}YY@{}}
    \toprule
    Surface & Contents & Role in the case \\
    \midrule
    Loan package & Borrower identity, income and tax documents, assets, property details, credit information, and program-specific forms & Primary evidence \\
    Email inbox & Messages from the borrower and third parties & May confirm or contradict a document value \\
    Verification portal & Verified values for designated fields & Authoritative source when sources conflict \\
    Application form & Required application fields & The agent enters each value and its source \\
    Underwriting screen & Readiness, conditions, risk flags, decision, and rationale & Records the agent's assessment and recommendation \\
    \bottomrule
  \end{tabularx}
\end{table}

\subsection{Case generation and difficulty}
\label{sec:cases}

A seeded generator produces ten cases for each program and difficulty level ($5 \times 3 \times 10 = 150$), using synthetic rules that mimic workflow complexity, not official policy. Difficulty rises with the complexity and unreliability of the evidence (Table~\ref{tab:difficulty}). The gold decisions are 50 Approve, 60 Suspend, and 40 Deny.

\begin{table}[htbp]
  \caption{Difficulty levels.}
  \label{tab:difficulty}
  \centering
  \small
  \begin{tabularx}{\textwidth}{@{}L{3.2cm}Y@{}}
    \toprule
    Level & Evidence characteristics \\
    \midrule
    Beginner & Relatively direct files with few distractors \\
    Intermediate & Conflicts between sources, such as an email that disagrees with a pay stub \\
    Advanced & Eligibility edge cases, weak credit, limited reserves, distractor documents, noisy text, and DSCR-specific challenges \\
    \bottomrule
  \end{tabularx}
\end{table}

\subsection{Task protocol}

Each case has seven steps:

\begin{enumerate}
  \item Identify the loan program.
  \item Gather evidence from the available sources.
  \item Complete the required application fields and cite the source of each entered value.
  \item Where sources conflict, reconcile the discrepancy using the source that the environment designates as verified.
  \item Assess readiness and record any conditions.
  \item Select the applicable risk flags.
  \item Issue an Approve, Suspend, or Deny recommendation with a rationale, and submit.
\end{enumerate}

Answer keys are hidden from the agent.

\subsection{Scoring}
\label{sec:scoring}

The case score is a weighted sum of six components, each between 0 and 1 (Table~\ref{tab:scoring}):
\begin{equation}
  S = \sum_k w_k s_k, \text{ and } S \text{ is replaced by } \min(S,\, 0.50) \text{ when the final decision is incorrect.}
\end{equation}
A case passes when $S \geq 0.80$.

\begin{table}[htbp]
  \caption{Scoring components.}
  \label{tab:scoring}
  \centering
  \small
  \begin{tabularx}{\textwidth}{@{}L{3.3cm}L{1.1cm}YY@{}}
    \toprule
    Component & Weight & What it measures & Matching rule \\
    \midrule
    Application-field accuracy & 25\% & Correct values in the required application fields & Money within one cent; other fields match ignoring case \\
    Source-citation correctness & 20\% & Each entered value cites a source that contains it & The cited source is correct and the agent opened it \\
    Risk-flag selection & 15\% & Applicable flags selected and inapplicable flags avoided & Overlap with the gold flag set; an empty set matches an empty set \\
    Income and conflict reconciliation & 10\% & Conflicting values resolved to the verified source & If incomes conflict, the agent must open and enter the verified income \\
    Readiness and conditions & 10\% & Correct readiness status and required conditions & Ready only when no conditions remain \\
    Final decision with rationale & 20\% & Correct Approve, Suspend, or Deny with a supported rationale & Rule-based, with no LLM judge \citep{r58}: 70\% for the label, 30\% for overlap with the gold reason tags \\
    \bottomrule
  \end{tabularx}
\end{table}

A wrong decision caps the score at 0.50, so evidence handling alone cannot pass; with a correct decision, the agent still needs 75\% of the remaining credit (Appendix~\ref{app:derivations}). A wrong critical field caps the score at 0.79 and an uncited one at 0.69, so strong extraction can still fail. Weights and caps were set by design.

\subsection{Quality assurance}

Each case was checked for solvability, internal consistency, and answer leakage; the oracle scored 1.00 and the naive agent 0.36 (Section~\ref{sec:reference}) \citep{r41}. The workflow resembles processing and underwriting, but the cutoffs are synthetic, and the cases and rubric have not had a recorded expert review.

\section{Experimental Setup}
\label{sec:setup}

\subsection{Language-model agents}

All agents (Table~\ref{tab:agents}) received the same instructions and cases. The harness makes one model call per attempt: it passes the program, the required application fields, the available risk flags, every document (truncated to a fixed length), and the evidence records from the inbox and verification portal as one structured prompt, and the model returns the completed application, citations, readiness, flags, decision, and rationale in one response. There is no multi-turn tool loop, so the results measure single-pass reasoning over the whole case, not navigation of the workstation. In the original runs each case ran once: Claude Sonnet 4.5, GPT-4o, and Gemini 2.5 Flash at temperature 0 on August 11, 2026, and GPT-5.6 Luna, which rejects the temperature parameter, on August 12 with the same cases. Temperature 0 is not deterministic on hosted models \citep{r60,r61}. In October 2026 we reran the suite with Claude Sonnet 5.5, GPT-5.6 Luna, and Gemini 3.8 Flash, three tries per case (450 attempts per model); only Gemini accepts a temperature, set to 0. GPT-6 and open-weight models were not tested.

\paragraph{Two prompts.} The standard prompt, used in every run above, describes the task and the decision labels but states only the reserve, DSCR, and USDA income limits, and it tells the agent to prefer Suspend when material eligibility issues or conflicts remain unresolved. On October 15, 2026 (00:58--02:04 UTC) we reran the three current models, three tries per case, with a rules prompt that adds the synthetic thresholds for each program, the LTV, DTI, and reserve formulas, and the Approve, Suspend, and Deny policy, and drops the instruction to prefer Suspend. Everything else was unchanged, except that Claude Sonnet 5.5's output limit was raised from 1,200 to 4,000 tokens after its first responses were cut off.

\begin{table}[htbp]
  \caption{Language-model agents and settings.}
  \label{tab:agents}
  \centering
  \small
  \begin{tabularx}{\textwidth}{@{}L{2.4cm}L{1.9cm}YYL{2.9cm}@{}}
    \toprule
    Agent & Provider & API identifier & Sampling and reasoning settings & Run date \\
    \midrule
    Claude Sonnet 4.5 & Anthropic & \texttt{claude-sonnet-4-5} & Temperature 0 & August 11, 2026, 16:15--16:35 UTC \\
    GPT-4o & OpenAI & \texttt{gpt-4o} (alias; no dated snapshot) & Temperature 0 & August 11, 2026, 16:49--16:58 UTC \\
    Gemini 2.5 Flash & Google (Vertex AI) & \texttt{gemini-2.5-flash} & Temperature 0 & August 11, 2026, 16:35--16:42 UTC \\
    GPT-5.6 Luna & OpenAI & \texttt{gpt-5.6-luna} & Temperature not supported & August 12, 2026, 17:21--17:43 UTC \\
    \midrule
    Claude Sonnet 5.5 & Anthropic & \texttt{claude-sonnet-5-5} & Temperature not supported & October 7, 2026, 18:09--19:24 UTC \\
    GPT-5.6 Luna & OpenAI & \texttt{gpt-5.6-luna} & Temperature not supported & October 7--8, 2026, 19:24--01:37 UTC \\
    Gemini 3.8 Flash & Google & \texttt{gemini-3.8-flash} & Temperature 0 & October 7, 2026, 16:55--18:08 UTC \\
    \bottomrule
  \end{tabularx}
\end{table}

\subsection{Reference agents}
\label{sec:reference}

Three agents without a language model bound the score range, all scored by the same grader. The oracle copies the answer key (score 1.00, every case passed). The naive agent enters the gold field values, cites nothing, marks every file ready, and approves every loan (0.36, no passes). The document heuristic reads the visible documents with simple patterns and applies the benchmark's own program thresholds for credit score, LTV, reserves, and DSCR, but does not compute DTI; it never sees the answer key (0.667, no passes).

\subsection{Procedure}

All agents ran on the same 150 cases, with no skipping or selective reruns. Costs are list prices on the run dates.

\subsection{Statistical analysis}

Mean scores have 95\% intervals from a case bootstrap (1,000 resamples, 2.5th and 97.5th percentiles, seed 4219) \citep{r62}; for the October reruns, each case's three tries are resampled together. Pass rates use Wilson intervals \citep{r63} for single runs and the same case bootstrap for the reruns. With 150 cases, a pass-rate interval near 40\% spans about $\pm$8 points. Paired comparisons (paired bootstrap, McNemar's test \citep{r64}, Holm adjustment \citep{r65}) are left to future work.

\section{Results}
\label{sec:results}

\subsection{Overall performance}

In the original runs, Claude Sonnet 4.5 scored best (mean 0.69, pass rate 41\%), followed by GPT-4o (0.66), Gemini 2.5 Flash (0.64), and GPT-5.6 Luna (0.61) (Table~\ref{tab:overall}). No agent passed half the cases, and all pass-rate intervals overlap; only the Claude Sonnet 4.5 and GPT-5.6 Luna mean-score intervals do not.

GPT-5.6 Luna had the lowest mean but the second-highest pass rate, consistent with some very low scores from incomplete citations and unsaved applications.

\begin{table}[htbp]
  \caption{Overall benchmark performance (150 cases).}
  \label{tab:overall}
  \centering
  \small
  \begin{tabularx}{\textwidth}{@{}L{2.5cm}YYYL{1.6cm}L{1.8cm}@{}}
    \toprule
    Agent & Mean score (95\% interval) & Pass rate, $S \geq 0.80$ (95\% CI) & Correct decisions & Approx.\ API cost per run & Approx.\ cost per passing case \\
    \midrule
    Claude Sonnet 4.5 & 0.69 (0.662--0.721) & 41\% (33--49\%) & 81 / 150 (54.0\%) & \$2.46 & \$0.040 \\
    GPT-4o & 0.66 (0.632--0.687) & 33\% (26--41\%) & 71 / 150 (47.3\%) & \$1.30 & \$0.026 \\
    Gemini 2.5 Flash & 0.64 (0.613--0.666) & 32\% (25--40\%) & 60 / 150 (40.0\%) & \$0.34 & \$0.007 \\
    GPT-5.6 Luna & 0.61 (0.573--0.647) & 35\% (28--43\%) & 62 / 150 (41.3\%) & \$0.23 & \$0.004 \\
    \midrule
    Document heuristic & 0.67 & 0\% (0--2.5\%) & 97 / 150 (64.7\%) & None & None \\
    Naive baseline & 0.36 & 0\% (0--2.5\%) & 50 / 150 (33.3\%) & None & None \\
    Oracle & 1.00 & 100\% (97.5--100\%) & 150 / 150 (100\%) & None & None \\
    \bottomrule
  \end{tabularx}

  \smallskip
  \parbox{\textwidth}{\footnotesize A run is one pass over all 150 cases. Always choosing Suspend gets 60 of 150 decisions right (40.0\%). Intervals were not computed for the reference agents. Cost per passing case is the run cost divided by the number of passed cases.}
\end{table}

\subsection{Current models, three tries per case}

Claude Sonnet 4.5 retired on November 30, 2026 \citep{r59}, so we reran the same cases with three current models, three tries each (Table~\ref{tab:october}; not pooled with Table~\ref{tab:overall}). Sonnet 5.5 and Luna were close on mean score and pass rate, but passing was not stable across tries: Sonnet 5.5 passed 35 cases on all three tries and 44 on only one or two, and Luna 41 and 32 (\passk{3} of 23.3\% and 27.3\%). Gemini 3.8 Flash had the highest decision accuracy but passed no case: it never chose Deny, and its field-value score (0.646) was far below the others' (0.92 to 0.93; Table~\ref{tab:components}). Luna chose Suspend in 422 of 450 attempts.

\begin{table}[htbp]
  \caption{Current models, three tries per case (450 attempts per model).}
  \label{tab:october}
  \centering
  \small
  \begin{tabularx}{\textwidth}{@{}L{2.5cm}YYYYL{1.8cm}@{}}
    \toprule
    Agent & Mean score (95\% interval) & Pass rate, $S \geq 0.80$ (95\% CI) & Decision accuracy & \passk{3} (all three tries) & Approx.\ API cost (450 attempts) \\
    \midrule
    Claude Sonnet 5.5 & 0.662 (0.635--0.689) & 37.8\% (31--44\%) & 43.8\% (197/450) & 23.3\% (35/150) & \$14.44 \\
    GPT-5.6 Luna & 0.656 (0.628--0.684) & 38.0\% (31--45\%) & 42.2\% (190/450) & 27.3\% (41/150) & \$0.71 \\
    Gemini 3.8 Flash & 0.635 (0.615--0.655) & 0.0\% & 52.0\% (234/450) & 0.0\% & \$2.00 \\
    \bottomrule
  \end{tabularx}

  \smallskip
  \parbox{\textwidth}{\footnotesize Pass and decision rates are shares of 450 attempts. Intervals resample the 150 cases with each case's three tries kept together. \passk{3} is the share of cases passed on all three tries. Costs are token-based estimates at list prices for all 450 attempts.}
\end{table}

\subsection{What the mean score rewards}

The document heuristic scored 0.67, above three language models, without passing a case. It chose the right decision in 97 of 150 cases (64.7\%), against 81 for Claude Sonnet 4.5 and 52.0\% of attempts for Gemini 3.8 Flash. Always choosing Suspend is right 40\% of the time, and Gemini 2.5 Flash did no better. The heuristic gets every gold Approve right and turns most Suspend files into Approve (Table~\ref{tab:confusion}); it fails because filling the application and citing sources also count.

The setup explains the gap. Gold decisions follow fixed synthetic thresholds for each program, and the heuristic applies those thresholds to the values it extracts; it misses most gold Suspends because it does not compute DTI. The language-model agents were never shown the credit-score, LTV, or DTI cutoffs (the documents state only the reserve, DSCR, and USDA income limits), and their prompt asks them to prefer Suspend when eligibility issues remain unresolved, which matches their over-suspension (Table~\ref{tab:confusion}). Under the standard prompt, decision accuracy therefore measures, in part, whether an agent can infer unstated cutoffs. The rules prompt tests this directly.

\subsection{Current models with the program rules in the prompt}
\label{sec:rules}

Given the thresholds and decision policy, Claude Sonnet 5.5 and GPT-5.6 Luna roughly doubled their pass rates, to 74.7\% and 70.7\%, and chose the right decision in 86.9\% and 87.8\% of attempts, above the document heuristic's 64.7\% (Table~\ref{tab:rules}). The intervals do not overlap with the standard-prompt runs. Passing also became more stable: Sonnet 5.5 passed 93 cases on all three tries (\passk{3} of 62.0\%) and Luna 71 (47.3\%). Over-suspension largely disappeared: Sonnet 5.5 decided every gold Suspend and gold Deny attempt correctly, and its remaining errors were 59 gold-Approve attempts sent to Suspend (Table~\ref{tab:confusion-rules}).

Gemini 3.8 Flash had the highest decision accuracy (91.1\%) but still passed no case, because its application-field and readiness scores stayed low (0.65 and 0.11; Table~\ref{tab:components-rules}). Readiness remained the weakest component for every model (0.11 to 0.40), so knowing the rules fixed most decisions but not the judgment of whether a file is ready.

\begin{table}[htbp]
  \caption{Current models with the program rules in the prompt, three tries per case (450 attempts per model).}
  \label{tab:rules}
  \centering
  \small
  \begin{tabularx}{\textwidth}{@{}L{2.5cm}YYYYL{1.8cm}@{}}
    \toprule
    Agent & Mean score (95\% interval) & Pass rate, $S \geq 0.80$ (95\% CI) & Decision accuracy & \passk{3} (all three tries) & Approx.\ API cost (450 attempts) \\
    \midrule
    Claude Sonnet 5.5 & 0.847 (0.823--0.872) & 74.7\% (69--81\%) & 86.9\% (391/450) & 62.0\% (93/150) & \$14.20 \\
    GPT-5.6 Luna & 0.829 (0.807--0.849) & 70.7\% (65--76\%) & 87.8\% (395/450) & 47.3\% (71/150) & \$0.64 \\
    Gemini 3.8 Flash & 0.741 (0.727--0.753) & 0.0\% & 91.1\% (410/450) & 0.0\% & \$2.12 \\
    \midrule
    \multicolumn{6}{@{}l}{\footnotesize Standard prompt, for comparison (Table~\ref{tab:october}): pass rates 37.8\%, 38.0\%, 0.0\%; decision accuracy 43.8\%, 42.2\%, 52.0\%.} \\
    \bottomrule
  \end{tabularx}

  \smallskip
  \parbox{\textwidth}{\footnotesize Same 150 cases, grader, and interval method as Table~\ref{tab:october}. Only the prompt differs (Section~\ref{sec:setup}).}
\end{table}

\subsection{Skill-level performance}

Citation, extraction, and income reconciliation were stronger than readiness and the final decision. In the October reruns, Sonnet 5.5 and Luna scored 0.99 or higher on citations and income checks and 0.92 to 0.93 on field values, but 0.43 to 0.47 on readiness and 0.52 on the decision (Table~\ref{tab:components}). With the rules in the prompt the decision component rose to 0.89 to 0.93, while readiness stayed at 0.37 to 0.40 for Sonnet 5.5 and Luna and fell to 0.11 for Gemini 3.8 Flash (Table~\ref{tab:components-rules}).

\subsection{Final decisions}

Wrong decisions were the main failure: 69 of 150 for Claude Sonnet 4.5, 79 for GPT-4o, 88 for GPT-5.6 Luna, and 90 for Gemini 2.5 Flash. Because they cap the score, decision accuracy bounds the pass rate. Error direction matters: a wrong approval creates credit risk, a wrong denial harms the applicant, and an unnecessary suspension delays the file. Under the standard prompt the current models rarely deny: Gemini 3.8 Flash never did, and Sonnet 5.5 and Luna denied 5 and 1 of 120 gold-Deny attempts; both sent most gold-Approve files to Suspend (Table~\ref{tab:confusion}). With the rules in the prompt, all three denied 114 to 120 of the 120 gold-Deny attempts (Table~\ref{tab:confusion-rules}). The original runs did not record which wrong label was chosen.

\subsection{Performance by difficulty}

For Claude Sonnet 4.5, intermediate cases scored highest (0.82, 60\% pass), above beginner (0.67, 44\%) and advanced (0.59, 18\%) (Table~\ref{tab:bydifficulty}). The October reruns show the same pattern: intermediate cases had the highest pass rates for Sonnet 5.5 (68\%) and Luna (84\%) (Table~\ref{tab:groups}). The pattern follows from the gold decisions, which track difficulty: beginner cases are Approve, intermediate cases Suspend, and advanced cases Deny, except VA advanced cases, which are Suspend. Under the standard prompt, agents that over-suspend do best where Suspend is correct, so the difficulty results largely restate the decision results rather than measuring evidence difficulty on its own.

\begin{table}[htbp]
  \caption{Performance by difficulty level, Claude Sonnet 4.5.}
  \label{tab:bydifficulty}
  \centering
  \small
  \begin{tabularx}{\textwidth}{@{}YYYY@{}}
    \toprule
    Difficulty & Cases & Mean score & Pass rate (95\% CI) \\
    \midrule
    Beginner & 50 & 0.67 & 44\% (31--58\%) \\
    Intermediate & 50 & 0.82 & 60\% (46--72\%) \\
    Advanced & 50 & 0.59 & 18\% (10--31\%) \\
    \bottomrule
  \end{tabularx}
\end{table}

\subsection{Performance by loan program}

VA cases were easiest (26 of 30 passed) and USDA hardest (2 of 30) (Table~\ref{tab:byprogram}). In the October reruns VA was again easiest, but USDA was not the hardest (38\% for Sonnet 5.5; Table~\ref{tab:groups}), so the gap likely reflects how the generator builds each program rather than real underwriting difficulty. VA is the one program with no gold Deny, which favors agents that over-suspend.

\begin{table}[htbp]
  \caption{Performance by loan program, Claude Sonnet 4.5.}
  \label{tab:byprogram}
  \centering
  \small
  \begin{tabularx}{\textwidth}{@{}YYYY@{}}
    \toprule
    Program & Cases & Mean score & Pass rate (95\% CI) \\
    \midrule
    FHA & 30 & 0.63 & 33\% (19--51\%) \\
    VA & 30 & 0.86 & 87\% (70--95\%) \\
    USDA & 30 & 0.62 & 7\% (2--21\%) \\
    Jumbo & 30 & 0.67 & 37\% (22--54\%) \\
    DSCR & 30 & 0.69 & 40\% (25--58\%) \\
    \bottomrule
  \end{tabularx}
\end{table}

\subsection{Cost}

A full original run cost \$0.23 (GPT-5.6 Luna) to \$2.46 (Claude Sonnet 4.5), about \$0.0015 to \$0.016 per case. The rules prompt barely changed cost (Tables~\ref{tab:october} and~\ref{tab:rules}). On pass rate, Luna and Claude Sonnet 4.5 form the cost frontier \citep{r44}, though the differences are within the intervals.

\section{Discussion}
\label{sec:discussion}

\subsection{Evidence handling and judgment}

Agents handled evidence better than judgment: they extracted, cited, and reconciled values more reliably than they assessed readiness or decided, as other agent benchmarks report \citep{r14,r15,r19,r38}. Reconciliation has an explicit authoritative source; readiness and decisions require applying rules to the whole file. The rules prompt separates the two causes: once the rules were stated, decisions became mostly correct, so much of the decision gap was missing information, not weak reasoning. Readiness did not improve, which points to a judgment the rules alone do not supply.

\subsection{Choosing headline metrics}

No single number captures a workflow \citep{r13}. A heuristic that makes more correct decisions than any model under the standard prompt yet passes no case, and a model that decides 91\% of attempts correctly with the rules yet passes none, show the limit of any single number, so results should lead with pass rate and decision accuracy, report the components, test alternative weights and caps \citep{r41,r43}, and add \passk{k} over repeated runs \citep{r16}.

\subsection{Implications for system design}

Three design choices follow: separate policy evaluation from extraction, so a deterministic engine applies the rules and the model only extracts inputs; keep provenance for every value (document, field, page); and make the rules behind a recommendation visible. Suspend should follow from evidence that is actually missing, not from uncertainty about the rules: over-suspension was the most common error under the standard prompt and mostly disappeared once the rules were stated.

These controls match the NIST AI Risk Management Framework \citep{r66,r67}, GSE AI governance requirements \citep{r8,r9}, and adverse-action rules \citep{r11,r12}. The EU AI Act treats creditworthiness assessment as high-risk \citep{r68} from December 2, 2027 \citep{r69}, and Colorado's SB26-189 requires disclosures and appeal rights for automated decisions, including lending decisions, from January 1, 2027 \citep{r70}. Agents like these should support, not replace, qualified human review.

\section{Limitations}

\paragraph{Synthetic data.} Synthetic rules and documents miss real-world complexity, may be easier than real files \citep{r48}, and are no evidence of compliance \citep{r1,r3,r4,r5}.

\paragraph{Scope.} U.S.\ mortgage workflows only.

\paragraph{Case diversity.} The financial figures are fixed for each program and difficulty level, and the seeds vary only the text, so the 150 cases contain 15 financial scenarios. Source identifiers include the loan identifier, which encodes the difficulty level and therefore the gold decision; a second suite version should vary the figures per seed and use opaque identifiers.

\paragraph{Evaluation design.} One model call per attempt with the whole case in the prompt and no tool loop (Section~\ref{sec:setup}); two prompt variants, the rules one tested on the current models only; one run per case originally and three in October; hosted models are not deterministic \citep{r60}; Tables~\ref{tab:bydifficulty} and~\ref{tab:byprogram} cover Claude Sonnet 4.5 only; Table~\ref{tab:groups} gives the October reruns.

\paragraph{Model currency.} Claude Sonnet 4.5 retired on November 30, 2026 \citep{r59}; GPT-6 and open-weight models were not tested.

\paragraph{Scoring.} The grader is rule-based. Weights and caps were set by design; sensitivity and agreement with expert judgment are not yet reported.

\paragraph{Decision rules.} The standard prompt did not show the credit-score, LTV, and DTI cutoffs that set most gold decisions and told agents to prefer Suspend when issues remained. The rules prompt (Section~\ref{sec:rules}) removes both, but it changes two things at once, so it does not separate the effect of the stated thresholds from that of dropping the Suspend preference.

\paragraph{Missing analyses.} No error taxonomy, calibration, or paired tests, and no confusion matrices for the original runs.

\paragraph{Fairness.} Disparate treatment was not tested; prior work found it in language-model underwriting \citep{r23,r39}.

\paragraph{Contamination.} Public cases may enter training data; a private held-out split with canary strings would prevent this \citep{r44,r49}.

\paragraph{Competing interests.} Addy AI built the benchmark and sells mortgage AI software; none of the evaluated agents is an Addy product.

\section{Conclusion}

Mortgage-Bench tests agents on the full mortgage-processing chain, from evidence to a documented recommendation. Current models handle documents and citations better than readiness and decisions. Under a prompt that leaves most program thresholds unstated, none passes half the cases, and a heuristic that applies the benchmark's own thresholds makes more correct decisions than any model. Given the rules, the two strongest models pass about three quarters of attempts and decide 87--88\% correctly, but readiness stays weak. Agents should be given, or tested on, the rules they are expected to apply. High-stakes agents should be evaluated end to end, with outcome-based metrics and repeated runs.

\section*{Declarations}

\paragraph{Data and code availability.} The generator, the 150 cases (suite \texttt{mortgage-bench-development-v1}, version 1.0.0), answer keys, grader, harness, both prompts, and all run outputs are in an Addy AI repository (\url{https://github.com/addy-ai/mortgage-bench}) that is not public; reviewers can request access and rerun with their own API keys.

\paragraph{Competing interests.} The authors are affiliated with Addy AI, which develops mortgage AI software and owns and licenses Mortgage-Bench.

\paragraph{Ethics.} All borrower data is synthetic.

\paragraph{Funding.} This work was funded by Addy AI.

\paragraph{Author contributions.} Nathan Sekar built the benchmark, ran the evaluations, and wrote the first draft. Jo\~ao Aires de Matos revised the manuscript. Michael Vandi initiated the paper.

\paragraph{Use of AI tools.} Claude (Anthropic) helped edit the manuscript and check references; the authors reviewed the final text.

\appendix

\renewcommand{\thetable}{A\arabic{table}}
\renewcommand{\theHtable}{A\arabic{table}}
\setcounter{table}{0}

\section*{Appendix A: Additional Results}\addcontentsline{toc}{section}{Appendix A: Additional Results}
\label{app:results}

\begin{table}[htbp]
  \caption{Mean component scores for the October reruns, standard prompt (0 to 1; 450 attempts per model).}
  \label{tab:components}
  \centering
  \small
  \begin{tabularx}{\textwidth}{@{}L{5.4cm}YYY@{}}
    \toprule
    Component (weight) & Claude Sonnet 5.5 & GPT-5.6 Luna & Gemini 3.8 Flash \\
    \midrule
    Application-field accuracy (25\%) & 0.923 & 0.932 & 0.646 \\
    Source-citation correctness (20\%) & 0.999 & 0.993 & 1.000 \\
    Risk-flag selection (15\%) & 0.825 & 0.797 & 0.676 \\
    Income and conflict reconciliation (10\%) & 1.000 & 0.998 & 0.904 \\
    Readiness and conditions (10\%) & 0.425 & 0.471 & 0.297 \\
    Final decision with rationale (20\%) & 0.524 & 0.522 & 0.594 \\
    \midrule
    Decision accuracy (share of attempts) & 43.8\% & 42.2\% & 52.0\% \\
    \bottomrule
  \end{tabularx}
\end{table}

\begin{table}[htbp]
  \caption{Decision confusion matrices (rows: gold decision; columns: agent decision). The heuristic ran once on 150 cases; each October model ran three times (450 attempts). The original model runs did not store wrong labels.}
  \label{tab:confusion}
  \centering
  \small
  \begin{tabularx}{\textwidth}{@{}L{3.4cm}L{2.4cm}YYYY@{}}
    \toprule
    Agent & Gold decision & Approve & Suspend & Deny & Total \\
    \midrule
    Document heuristic & Approve & 50 & 0 & 0 & 50 \\
     & Suspend & 50 & 10 & 0 & 60 \\
     & Deny & 0 & 3 & 37 & 40 \\
    \midrule
    Claude Sonnet 5.5 & Approve & 40 & 110 & 0 & 150 \\
     & Suspend & 28 & 152 & 0 & 180 \\
     & Deny & 0 & 115 & 5 & 120 \\
    \midrule
    GPT-5.6 Luna & Approve & 18 & 132 & 0 & 150 \\
     & Suspend & 9 & 171 & 0 & 180 \\
     & Deny & 0 & 119 & 1 & 120 \\
    \midrule
    Gemini 3.8 Flash & Approve & 117 & 33 & 0 & 150 \\
     & Suspend & 63 & 117 & 0 & 180 \\
     & Deny & 0 & 120 & 0 & 120 \\
    \bottomrule
  \end{tabularx}
\end{table}

\begin{table}[htbp]
  \caption{Mean component scores with the program rules in the prompt (0 to 1; 450 attempts per model).}
  \label{tab:components-rules}
  \centering
  \small
  \begin{tabularx}{\textwidth}{@{}L{5.4cm}YYY@{}}
    \toprule
    Component (weight) & Claude Sonnet 5.5 & GPT-5.6 Luna & Gemini 3.8 Flash \\
    \midrule
    Application-field accuracy (25\%) & 0.890 & 0.940 & 0.650 \\
    Source-citation correctness (20\%) & 0.999 & 0.976 & 1.000 \\
    Risk-flag selection (15\%) & 0.856 & 0.902 & 0.795 \\
    Income and conflict reconciliation (10\%) & 1.000 & 0.989 & 0.898 \\
    Readiness and conditions (10\%) & 0.402 & 0.371 & 0.105 \\
    Final decision with rationale (20\%) & 0.890 & 0.907 & 0.927 \\
    \midrule
    Decision accuracy (share of attempts) & 86.9\% & 87.8\% & 91.1\% \\
    \bottomrule
  \end{tabularx}
\end{table}

\begin{table}[htbp]
  \caption{Decision confusion matrices with the program rules in the prompt (rows: gold decision; columns: agent decision; 450 attempts per model).}
  \label{tab:confusion-rules}
  \centering
  \small
  \begin{tabularx}{\textwidth}{@{}L{3.4cm}L{2.4cm}YYYY@{}}
    \toprule
    Agent & Gold decision & Approve & Suspend & Deny & Total \\
    \midrule
    Claude Sonnet 5.5 & Approve & 91 & 59 & 0 & 150 \\
     & Suspend & 0 & 180 & 0 & 180 \\
     & Deny & 0 & 0 & 120 & 120 \\
    \midrule
    GPT-5.6 Luna & Approve & 118 & 18 & 14 & 150 \\
     & Suspend & 0 & 163 & 17 & 180 \\
     & Deny & 0 & 6 & 114 & 120 \\
    \midrule
    Gemini 3.8 Flash & Approve & 120 & 30 & 0 & 150 \\
     & Suspend & 9 & 170 & 1 & 180 \\
     & Deny & 0 & 0 & 120 & 120 \\
    \bottomrule
  \end{tabularx}
\end{table}

\begin{table}[htbp]
  \caption{Mean score and pass rate by difficulty level and loan program, October reruns (150 attempts per difficulty level, 90 per program).}
  \label{tab:groups}
  \centering
  \small
  \begin{tabularx}{\textwidth}{@{}L{5.4cm}YYY@{}}
    \toprule
    Group & Claude Sonnet 5.5 & GPT-5.6 Luna & Gemini 3.8 Flash \\
    \midrule
    Beginner & 0.60 / 23\% & 0.55 / 12\% & 0.72 / 0\% \\
    Intermediate & 0.79 / 68\% & 0.84 / 84\% & 0.63 / 0\% \\
    Advanced & 0.60 / 23\% & 0.58 / 18\% & 0.56 / 0\% \\
    \midrule
    FHA & 0.63 / 29\% & 0.62 / 29\% & 0.62 / 0\% \\
    VA & 0.81 / 72\% & 0.77 / 63\% & 0.70 / 0\% \\
    USDA & 0.65 / 38\% & 0.62 / 33\% & 0.62 / 0\% \\
    Jumbo & 0.59 / 23\% & 0.63 / 37\% & 0.62 / 0\% \\
    DSCR & 0.63 / 27\% & 0.63 / 28\% & 0.62 / 0\% \\
    \bottomrule
  \end{tabularx}
\end{table}

\section*{Appendix B: Derivations}\addcontentsline{toc}{section}{Appendix B: Derivations}\setcounter{section}{1}\refstepcounter{section}
\label{app:derivations}

\paragraph{Pass condition with a correct decision.} The decision component carries a weight of 0.20, so with full decision credit $S = 0.20 + \sum_{k \neq d} w_k s_k$, where the remaining weights sum to 0.80. The condition $S \geq 0.80$ requires $\sum_{k \neq d} w_k s_k \geq 0.60$, which is 75\% of the non-decision weight.

\paragraph{Interval width.} For 61 passes in 150 cases, the Wilson 95\% interval is 33.1\% to 48.7\%, a half-width of about 7.8 percentage points.

\end{document}